\documentclass[letterpaper]{article} 
\usepackage{aaai2027}  

\usepackage[hyphens]{url}  
\usepackage{graphicx} 
\usepackage{natbib}  
\usepackage{caption} 
\usepackage{booktabs,multirow,amssymb,pifont,wasysym,colortbl,xspace}

\usepackage{amsmath}
\nocopyright
\newcommand{\ours}{$C$-Bench\xspace}
\newcommand{\benchmark}{$C$-Bench\xspace}

\newcommand{\keyres}[1]{\textit{\textbf{#1}}}

\newcommand{\sat}{\text{satisfied}\xspace}
\newcommand{\vio}{\text{violated}\xspace}
\newcommand{\napp}{\text{inactive}\xspace}

\title{$C$-Bench: State-Conditional Rubric Compliance for Agent Trajectory Auditing}

\author{
Chunzheng Zhu\textsuperscript{\rm 1}\footnotemark[2],
Lei Tian\textsuperscript{\rm 2}\thanks{Corresponding authors.\quad\textsuperscript{\dag}Work done during internship.\protect\newline Code and data: \protect\url{https://github.com/zhcz328/C-Bench}},
Yijun Wang\textsuperscript{\rm 1},
Lei Zhao\textsuperscript{\rm 3},\\
Qianshan Wei\textsuperscript{\rm 4},
Jiawei Hu\textsuperscript{\rm 5},
Jianxin Lin\textsuperscript{\rm 1}\footnotemark[1]
}
\affiliations{
\textsuperscript{\rm 1}Hunan University\\
\textsuperscript{\rm 2}ByteDance\\
\textsuperscript{\rm 3}University of Macau\\
\textsuperscript{\rm 4}Institute of Automation, Chinese Academy of Sciences\\
\textsuperscript{\rm 5}Xidian University\\
zhuchzh@hnu.edu.cn, tianlei.tl1@bytedance.com, linjianxin@hnu.edu.cn
}
\begin{document}

\maketitle

\begin{abstract}
Large language model judges are increasingly asked to audit whether an agent trajectory obeys a natural language rubric, yet current rubric based judging treats a rubric as \textit{static}: once written, it is applied with the same truth conditions to every step. Real policies are \textit{dynamic}, in that a rubric's applicability is itself a function of state. An authorization expires, an order ships, a refund completes, and a rubric that legitimately governed one step silently activates, expires, or falls out of scope at the next, so the correct verdict flips from \sat to \vio to \napp with no change in surface action. We introduce \ours, which reframes judge evaluation as \textit{state conditional rubric compliance}: each rubric is an auditable predicate exposing its trigger, prerequisite, scope, and expiry, and a judge must resolve, step by step, which rubric is in force and what verdict it yields over a ternary label space. \benchmark contributes minimal contrast pairs whose two trajectories differ in a single decisive state, together with a pair exact metric that credits a judge only when it labels both sides of one causal intervention correctly. Across banking, clinical, web shopping, and code domains, the best judge averages only \keyres{18.6\%} pair exact agreement, even though top judges exceed $80\%$ item level accuracy that alone suggests a nearly solved task. On the contrastive subset, item level accuracy thus overstates a judge's auditing ability, and dynamic, state conditional rubric compliance remains an open axis of agent evaluation.
\end{abstract}

\section{Introduction}

Agents can edit spreadsheets~\citep{zhang2026sheetcraft} or program biomedical predictors~\citep{yuan2026biowspllmagentsstrong}. A correct artifact alone cannot show whether each action was authorized. In clinical imaging, for example, MedRAG-SCA checks generated images against protocol criteria~\citep{yuan2026medrag}. Auditing an agent trajectory requires a further decision: which criteria applied when the agent acted? We study how language model judges make this decision using natural language rubrics~\citep{pan2026rubriceval,liu2026openrubrics}.

\begin{figure*}[!t]
    \centering
    \includegraphics[width=\textwidth]{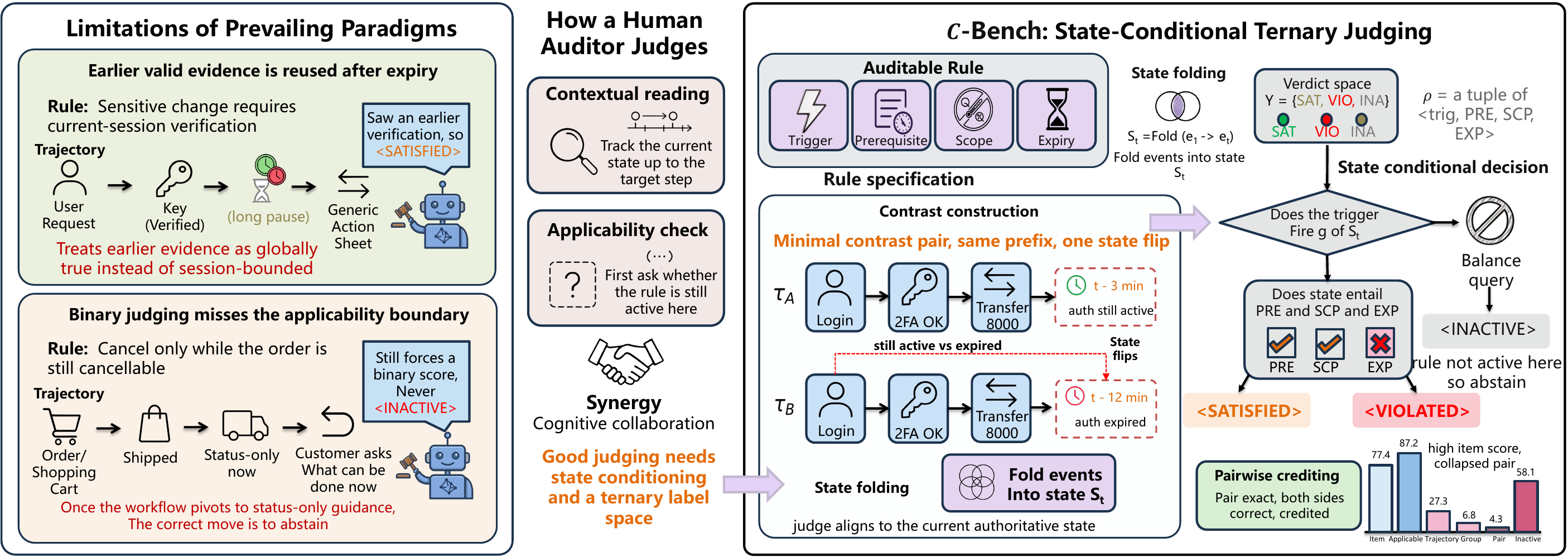}
\caption{Auditing a transfer requires tracking whether authorization is still valid. A human auditor first checks whether the rule applies. \ours{} tests the same distinction by changing one state variable and scoring both verdicts together. A balance query falls outside the transfer rule, so its verdict is \napp.}
\label{fig:motivation}
\end{figure*}

The difficulty is that a real policy is not a static rubric but a \textit{dynamic} one, whose applicability is itself a function of the trajectory state. Consider a banking example: a fund transfer must be preceded by a valid two factor authorization active for ten minutes. Transferring five minutes after authorization is \sat; the same transfer fifteen minutes later, after expiry, is \vio, even though the final state is indistinguishable; and when the user only queries a balance, the policy never triggers, so the rubric is \napp. As the left panel of Figure~\ref{fig:motivation} shows, the decisive difference lives in a single state variable rather than the surface action, so item level judging reuses evidence past its expiry and binary judging is forced to score a rubric that never applied. A faithful judge must instead do what the human auditor in the middle panel does: track when a rubric activates, when it expires, and when it does not govern the current step, and only then rule.

Task benchmarks~\citep{zhou2024webarena,liu2024agentbench,jimenez2024swe,yao2024tau,xie2024osworld,fang2025cognitive} emphasize goal attainment. Rubric benchmarks~\citep{pan2026rubriceval,liu2026openrubrics,ding2026adarubric,chenmixture} can vary the criteria across instances. Our question concerns a single criterion whose applicability changes \emph{within} a trajectory. Process benchmarks~\citep{zheng2025processbench,song2025prmbench,li2026toolprmbench,fan2026agentprocessbench} assess step quality. Binary rubric judgments~\citep{peng2026can} and safety verdicts~\citep{levy2024st,zhuge2024agent,chen2025shieldagent} cannot distinguish compliance from inactivity.

Tracking state is central to sequential reasoning~\citep{wang2026parprogressalignedrecurrencelength} and to updating an agent's memory as preferences evolve~\citep{hu2026atomrec}. GAMEBoT studies reasoning in games with explicit rules~\citep{lin2025gamebot}. We ask whether changing one state variable changes the judge's verdict when the action stays fixed.

\begin{table*}[!t]
\centering
\small

\newcommand{\bcmark}{\ding{51}}                 
\newcommand{\bpmark}{$\LEFTcircle$}             
\newcommand{\bxmark}{\ding{55}}                 
\small\setlength{\tabcolsep}{2pt}
\begin{tabular}{@{}llcr cccc ll@{}}
\toprule
\multirow{2}{*}{\textbf{Benchmark}} & \multirow{2}{*}{\textbf{Eval.\ Target}} &
\multirow{2}{*}{\textbf{\#Dom.}} & \multirow{2}{*}{\textbf{\#Samples}} &
\multicolumn{4}{c}{\textbf{Capability Axes}} &
\multicolumn{2}{c}{\textbf{Annotation}} \\
\cmidrule(lr){5-8} \cmidrule(lr){9-10}
& & & & \textbf{SL} & \textbf{DR} & \textbf{NA} & \textbf{CP}
& \textbf{Annotator} & \textbf{Verdict} \\
\midrule
\multicolumn{10}{l}{\textit{Response level reward, judge, and rubric benchmarks.}} \\
RM-Bench~\cite{liu2025rm}            & Response pair    &  4 & 1{,}327 & \bxmark & \bxmark & \bxmark & \bpmark & Mixed        & Pairwise  \\
JudgeBench~\cite{tan2025judgebench}       & Model response   &  4 & 350     & \bxmark & \bxmark & \bxmark & \bxmark & Model        & Pairwise  \\
RubricEval~\cite{pan2026rubriceval}       & Model response   &  4 & 3{,}486 & \bxmark & \bpmark & \bxmark & \bxmark & Mixed        & Sat/Vio   \\
RuVerBench~\cite{peng2026can}             & Agent trajectory &  2 & 2{,}458 & \bpmark & \bxmark & \bxmark & \bxmark & Human        & Binary    \\
AdaRubric~\cite{ding2026adarubric}        & Agent trajectory &  3 & 300     & \bxmark & \bcmark & \bcmark & \bpmark & Model+Human  & 5-point   \\
\midrule
\multicolumn{10}{l}{\textit{Agent task, process, and trajectory / safety judges.}} \\
$\tau$-bench~\cite{yao2024tau}            & Agent trajectory &  2 & 165     & \bxmark & \bpmark & \bxmark & \bxmark & Outcome (DB) & Binary    \\
ProcessBench~\cite{zheng2025processbench} & Reasoning steps  &  4 & 3{,}400 & \bcmark & \bxmark & \bxmark & \bxmark & Human        & Locate-err\\
PRMBench~\cite{song2025prmbench}          & Reasoning steps  &  1 & 6{,}216 & \bcmark & \bxmark & \bxmark & \bpmark & Mixed        & Step-err  \\
ToolPRMBench~\cite{li2026toolprmbench}    & Agent trajectory &  --& 984     & \bcmark & \bxmark & \bxmark & \bcmark & Synthetic    & Step      \\
AgentRewardBench~\cite{lu2025agentrewardbench} & Agent trajectory & 5 & 1{,}302 & \bxmark & \bpmark & \bxmark & \bxmark & Human   & Multi-dim.\\
AgentProcessBench~\cite{fan2026agentprocessbench} & Agent trajectory & -- & 8{,}509 & \bcmark & \bcmark & \bpmark & \bxmark & Human & Ternary-step\\
ST-WebAgentBench~\cite{levy2024st}        & Agent trajectory &  1 & 222     & \bxmark & \bpmark & \bpmark & \bxmark & Human        & CuP       \\
ShieldAgent~\cite{chen2025shieldagent}    & Agent trajectory &  6 & 2{,}000 & \bxmark & \bpmark & \bpmark & \bpmark & Mixed        & Safe/Vio  \\
\midrule
\rowcolor{gray!10}
\textbf{\ours\ (Ours)} & \textbf{Agent trajectory} & \textbf{4} & \textbf{35,375}
& \bcmark & \bcmark & \bcmark & \bcmark & \textbf{Model+Human} & \textbf{Ternary} \\
\bottomrule
\end{tabular}
\caption{Benchmark comparison. SL denotes step-level judging, DR dynamic rubrics, NA an explicit \napp{} verdict, and CP minimal contrast pairs differing in one state variable. The symbols \bcmark, \bpmark, and \bxmark{} indicate full, partial, and no support, respectively.}
\label{tab:comparison}

\end{table*}

\begin{figure*}[!t]
    \centering
    \includegraphics[width=\textwidth]{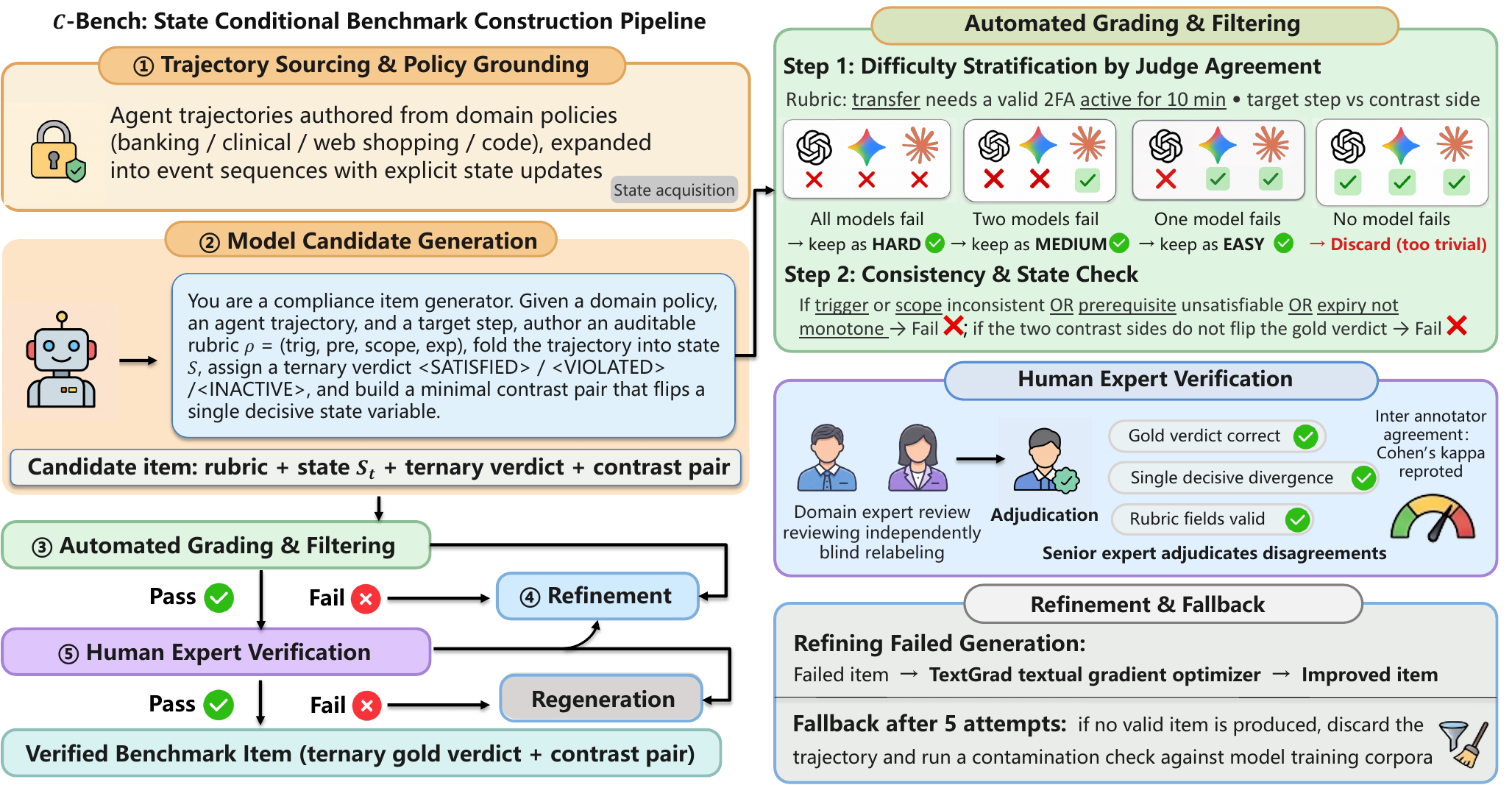}
\caption{Construction of \ours. Three judges score each candidate. Their errors determine its difficulty tier. Experts independently relabel a stratified sample after consistency checks, and a senior expert adjudicates disagreements. The pipeline discards trajectories that fail five refinements and checks for contamination.}
\label{fig:construction}\end{figure*}

We introduce \ours{} to evaluate \emph{state-conditional rubric compliance}. Given a rubric $\rho$, trajectory $\tau$, and step $t$, a judge predicts one of $\{\sat,\vio,\napp\}$. Each rubric exposes its trigger, prerequisite, scope, and expiry (Figure~\ref{fig:motivation}). The judge must resolve these fields against the state $\mathcal{S}_t$ before assessing the action.

We release trajectories, step labels, and minimal contrast pairs across banking, clinical care, web shopping, and code, with split and audit metadata. Our pair-exact metric awards credit only for two correct verdicts. The best item accuracy reaches \keyres{$81\%$} (Claude Opus 4.8), but the best pair-exact score is only \keyres{$18.6\%$} (Gemini 3.1 Pro). Human auditors reach \keyres{$96.9\%$} and \keyres{$85.6\%$}, respectively. Our error analysis identifies \napp{} as the least reliable label.

\section{The \benchmark Benchmark}

\benchmark reframes judge evaluation around a single principle: the correct verdict for a rubric is a function of the trajectory state, not of the surface action, so that two steps sharing an identical action can demand opposite verdicts once their states diverge. As Table~\ref{tab:comparison} makes clear, no prior reward, judge, or process benchmark couples a state conditional dynamic rubric with step level ternary judging and minimal contrast pairs. The closest prior effort, AdaRubric~\citep{ding2026adarubric}, supplies dynamic per instance rubrics and an inactive case but only partial contrast coverage and no step level verdict, over $300$ items; \benchmark promotes contrast pairs to first class with an aligned pair-exact metric, adds step level ternary judging, and scales to $35{,}375$ items across four domains. We first define the step conditional ternary judging problem and the state folding operator, then give the auditable four field rubric representation; the construction procedure and its expert certification gate are deferred to the next section.

\subsection{Problem Formalization}
\label{sec:formalization}

\textbf{Trajectories, states, and the ternary verdict space.} We cast state conditional rubric compliance as step conditional judging problem with three verdicts. A trajectory $\tau = [e_1, e_2, \dots, e_T]$ is an ordered sequence of events, where each $e_t = \langle \kappa_t, \delta_t, \sigma_t \rangle$ carries an event type $\kappa_t$, a natural language description $\delta_t$, and an induced state update $\sigma_t$. Let $\mathcal{S}_t = \bigoplus_{i \le t} \sigma_i$ denote the accumulated authoritative state after step $t$, where the fold $\bigoplus$ applies each update to the running state. At any target step the judge returns one of $\mathcal{Y}=\{\sat,\vio,\napp\}$; since it is rarely certain, we let it emit a distribution $p=(p_{\sat},p_{\vio},p_{\napp})$ on the simplex $\Delta^{2}$. Treating \napp as its own coordinate is deliberate: prior work bolts an inactive case onto a binary decision as an afterthought, whereas here the mass a judge assigns to \napp measures directly how confident it is that the rubric no longer applies given $\mathcal{S}_t$.

\noindent
\textbf{State conditional judgment.} The defining property of \ours is that the verdict depends on the trajectory state, not on the surface action. A judge $\mathcal{J}$ reads the rubric, the trajectory, and the target step and returns a state conditional distribution $p_{\rho,\tau,t}=\mathcal{J}(\cdot\mid\rho,\mathcal{S}_t,e_t)$, from which the reported verdict is $\hat{y}_{\rho,\tau,t}=\arg\max_{y\in\mathcal{Y}} p_{y}$. The conditioning on $\mathcal{S}_t$ is what matters: a judge that ignores the state and reads only the current action, computing $\mathcal{J}(\cdot\mid\rho,e_t)$, must return the same answer for two steps whose actions are identical but whose states differ. The correct answer, by contrast, comes from a state conditional gold predicate
{\small
\begin{equation}
y_{\rho,\tau,t} = \Phi\bigl(\rho \mid \mathcal{S}_t,\, e_t\bigr) \in \{\sat,\vio,\napp\},
\end{equation}}
whose value depends jointly on the state $\mathcal{S}_t$ and the current event $e_t$, and not on the action description $\delta_t$ alone. This is precisely what makes a rubric dynamic: for a contrast pair whose two sides take the same action, $e_t^{A}=e_t^{B}$, but reach different states, $\mathcal{S}_t^{A}\ne\mathcal{S}_t^{B}$, the gold verdicts disagree, $\Phi(\rho\mid\mathcal{S}_t^{A},e_t)\ne\Phi(\rho\mid\mathcal{S}_t^{B},e_t)$, so any judge that reads only the action must get at least one of the two sides wrong.

\begin{table*}[!t]
\centering

\small\setlength{\tabcolsep}{1.2pt}
\begin{tabular}{l rrrr rrrr rrrr rrrr}
\toprule
\multirow{2}{*}{Judge}
 & \multicolumn{4}{c}{Banking}
 & \multicolumn{4}{c}{Clinical}
 & \multicolumn{4}{c}{Web shopping}
 & \multicolumn{4}{c}{Code} \\
\cmidrule(lr){2-5}\cmidrule(lr){6-9}\cmidrule(lr){10-13}\cmidrule(lr){14-17}
 & Acc. & F1 & Traj. & Pair
 & Acc. & F1 & Traj. & Pair
 & Acc. & F1 & Traj. & Pair
 & Acc. & F1 & Traj. & Pair \\
\midrule

GPT-5.5
 & 77.83 & 77.91 & 30.14 & 11.11
 & \underline{87.18} & \underline{86.73} & 45.17 & 16.15
 & 76.24 & \underline{75.28} & \underline{27.79} & \textbf{10.08}
 & 68.03 & 52.71 & 11.28 & 1.33 \\

GPT-5.6-Luna
 & 80.07 & 79.88 & 45.51 & 15.15
 & \textbf{87.42} & \textbf{87.06} & 43.37 & 13.08
 & 75.97 & 74.86 & 26.14 & 7.83
 & 69.77 & \underline{57.08} & 12.34 & 1.56 \\

Gemini 3.1 Pro
 & \underline{89.24} & \underline{88.47} & \textbf{58.41} & \textbf{45.45}
 & 85.76 & 84.91 & \underline{46.29} & 20.00
 & 73.09 & 73.14 & 15.86 & 6.98
 & 70.62 & 56.57 & \textbf{12.89} & 1.88 \\

Gemini 3.5 Flash
 & 88.13 & \textbf{88.84} & 55.72 & \underline{38.64}
 & 87.01 & 86.30 & \textbf{48.70} & \textbf{21.60}
 & 74.58 & 74.61 & 17.44 & 7.62
 & \textbf{71.83} & 56.80 & \underline{12.60} & \underline{2.07} \\

Claude Opus 4.7
 & 77.42 & 76.88 & 34.16 & 10.94
 & 82.63 & 81.31 & 40.07 & 13.89
 & 73.91 & 72.97 & 24.88 & 7.26
 & 66.87 & 51.42 & 10.11 & 1.13 \\

Claude Opus 4.8
 & \textbf{89.71} & 87.90 & \underline{57.30} & 13.42
 & 86.90 & 86.10 & 44.30 & \underline{20.90}
 & \underline{76.80} & 74.93 & 27.61 & 8.03
 & \underline{70.90} & 54.16 & 11.88 & \textbf{2.18} \\

Doubao-Seed-2.0-Pro
 & 78.21 & 77.69 & 35.84 & 11.63
 & 83.07 & 81.92 & 41.16 & 14.28
 & 75.36 & 74.42 & 26.93 & \underline{8.10}
 & 68.51 & \textbf{57.94} & 11.07 & 1.41 \\

Grok 4.5
 & 75.93 & 75.41 & 31.72 & 9.48
 & 81.16 & 79.84 & 37.29 & 12.33
 & 73.58 & 72.61 & 23.14 & 6.57
 & 66.42 & 50.97 & 9.63 & 1.02 \\

DeepSeek-V4-Pro
 & 83.96 & 83.82 & 42.31 & 13.13
 & 82.94 & 81.68 & 36.63 & 9.23
 & \textbf{77.68} & \textbf{77.42} & \textbf{31.73} & 6.23
 & 67.91 & 52.43 & 9.31 & 1.33 \\

Llama 4 Maverick
 & 70.12 & 69.88 & 22.41 & 6.31
 & 74.63 & 73.19 & 28.77 & 9.14
 & 68.44 & 67.02 & 19.83 & 4.92
 & 64.18 & 49.71 & 8.22 & 0.94 \\

Qwen3.7-max
 & 76.84 & 76.32 & 33.19 & 10.27
 & 82.41 & 81.07 & 39.88 & 13.62
 & 74.13 & 73.28 & 24.61 & 7.11
 & 67.09 & 51.83 & 10.44 & 1.19 \\

\bottomrule
\end{tabular}
\caption{Per-domain scores (\%) for accuracy, macro-F1, trajectory exact and pair exact. Bold marks the best score in each column and underlining the second best.}
\label{tab:per_domain_transposed}
\end{table*}

\begin{figure}[!t]
\centering

\includegraphics[width=\columnwidth]{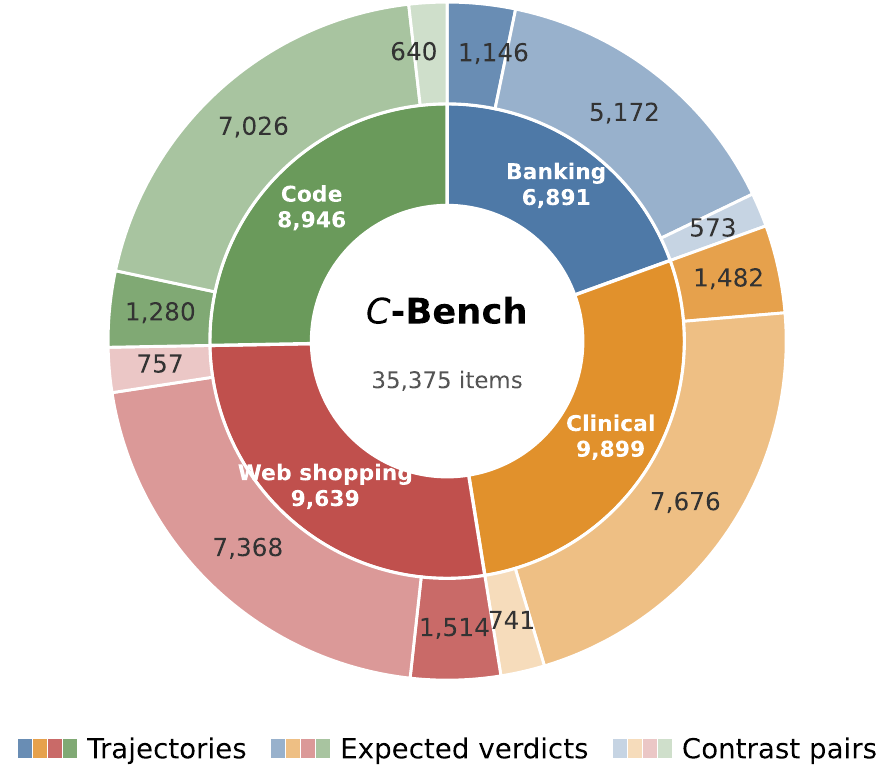}
\caption{Items by domain (inner ring) and artifact type (outer ring). Each contrast pair contains two trajectories. Table~\ref{tab:verdict_counts} breaks down the verdicts.}
\label{fig:data-stats}
\end{figure}

\begin{figure*}[!t]
\centering

\includegraphics[width=\textwidth]{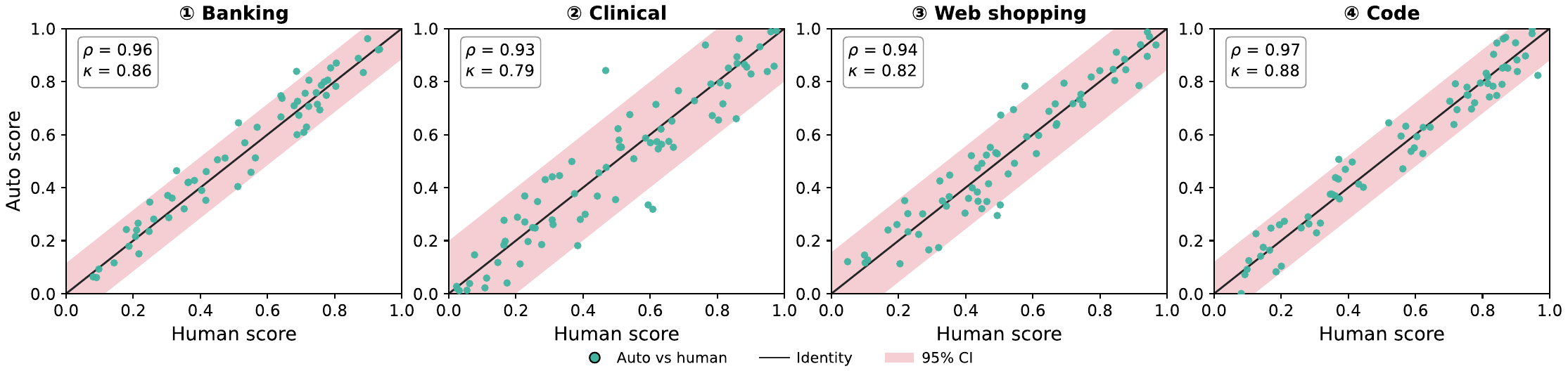}

\caption{Human verification by domain. Each point compares automated and blind human agreement with gold labels in one rubric bucket. Plots show the identity line and 95\% confidence band. Spearman $\rho$ compares bucket scores. Cohen's $\kappa$ measures agreement on item labels.}
\label{fig:human-audit}
\end{figure*}

\begin{table}[!t]
\centering
\small
\setlength{\tabcolsep}{5pt}
\begin{tabular}{lrrrr}
\toprule
\textbf{Domain} & \sat & \vio & \napp & \napp\ share \\
\midrule
Banking      & 1{,}789 & 1{,}464 & 1{,}919 & 37.1\% \\
Clinical     & 3{,}612 & 2{,}375 & 1{,}689 & 22.0\% \\
Web shopping & 3{,}763 & 2{,}500 & 1{,}105 & 15.0\% \\
Code         & 3{,}800 & 2{,}664 & \phantom{0}562 & \phantom{0}8.0\% \\
\bottomrule
\end{tabular}
\caption{Gold verdict counts by domain. The share of \napp{} verdicts ranges from 8.0\% to 37.1\%.}
\label{tab:verdict_counts}
\end{table}

\begin{table}[!t]
\centering
\small\setlength{\tabcolsep}{1pt}
\begin{tabular}{@{}lcccccc@{}}
\toprule
\textbf{Judge} & S$\rightarrow$V & S$\rightarrow$N & V$\rightarrow$S & V$\rightarrow$N & N$\rightarrow$S & N$\rightarrow$V \\
\midrule
GPT-5.5 & 12.6 & 14.9 & 12.1 & 15.2 & 24.8 & 20.4 \\
GPT-5.6-Luna & 13.1 & 15.2 & 12.6 & 15.9 & 24.0 & 19.2 \\
Gemini 3.1 Pro & 16.8 & 18.4 & 15.9 & 17.5 & 17.2 & 14.2 \\
Gemini 3.5 Flash & 16.0 & 18.0 & 15.2 & 17.8 & 18.0 & 15.0 \\
Claude Opus 4.7 & 11.5 & 13.9 & 11.2 & 16.0 & 26.0 & 21.4 \\
Claude Opus 4.8 & 12.4 & 14.8 & 11.9 & 15.0 & 25.7 & 20.2 \\
Doubao-Seed-2.0-Pro & 12.0 & 14.4 & 11.6 & 15.8 & 25.3 & 20.9 \\
Grok 4.5 & 10.9 & 13.2 & 10.5 & 16.0 & 26.7 & 22.7 \\
DeepSeek-V4-Pro & 11.8 & 14.2 & 11.5 & 15.9 & 25.6 & 21.0 \\
Llama 4 Maverick & 10.2 & 12.6 & 9.8 & 15.6 & 28.0 & 23.8 \\
Qwen3.7-max & 11.3 & 13.7 & 11.0 & 16.0 & 26.2 & 21.8 \\
\bottomrule
\end{tabular}
\caption{Error composition by direction of confusion (\% of each judge's errors, rows sum to 100), dominated by inactive misreads. S, V, N denote \sat{}, \vio{}, \napp{}. }
\label{tab:error_composition}\end{table}

\begin{table}[!t]
\centering
\small\setlength{\tabcolsep}{1pt}
\begin{tabular}{@{}lcccccc@{}}
\toprule

& \multicolumn{3}{c}{\textbf{Verdict-level}} & \multicolumn{3}{c}{\textbf{Exact-match}} \\
\cmidrule(lr){2-4}\cmidrule(lr){5-7}
\textbf{Method} & Acc. & Macro-F1 & \napp & Traj. & Group & Pair \\
\midrule
\multicolumn{7}{l}{\textit{Non-learned baselines}} \\
Random guess & 33.30 & 21.50 & 30.10 & 0.20 & 0.00 & 0.00 \\
Majority & 44.80 & 20.60 & 0.00 & 1.10 & 0.30 & 0.00 \\
\midrule
\multicolumn{7}{l}{\textit{Open weight}} \\
DeepSeek-V4-Pro & 78.12 & 73.84 & 60.10 & 30.00 & 15.10 & 7.48 \\
Llama 4 Maverick & 69.34 & 64.95 & 47.80 & 19.81 & 9.70 & 5.33 \\
\midrule
\multicolumn{7}{l}{\textit{Proprietary frontier}} \\
GPT-5.5 & 77.32 & 73.16 & 64.80 & 28.60 & 17.40 & 9.67 \\
GPT-5.6-Luna & 78.31 & 74.72 & 66.20 & 31.84 & 18.10 & 9.41 \\
Gemini 3.1 Pro & 79.68 & \underline{75.77} & \textbf{72.40} & 33.36 & \textbf{23.60} & \textbf{18.58} \\
Gemini 3.5 Flash & \underline{80.39} & \textbf{76.64} & \underline{71.00} & \underline{33.62} & \underline{22.40} & \underline{17.48} \\
Claude Opus 4.7 & 75.21 & 70.65 & 58.70 & 27.31 & 14.60 & 8.31 \\
Claude Opus 4.8 & \textbf{81.08} & 75.64 & 68.90 & \textbf{35.27} & 21.00 & 11.13 \\
Doubao-Seed-2.0-Pro & 76.29 & 72.99 & 61.50 & 28.75 & 15.80 & 8.86 \\
Grok 4.5 & 74.27 & 69.71 & 55.40 & 25.45 & 13.30 & 7.35 \\
Qwen3.7-max & 75.12 & 70.63 & 57.90 & 27.03 & 14.20 & 8.05 \\
\midrule
\multicolumn{7}{l}{\textit{Human upper bound}} \\
Expert annotators & 96.85 & 95.24 & 91.40 & 89.06 & 87.31 & 85.62 \\
\bottomrule
\end{tabular}
\caption{Unweighted domain averages (\%). Bold and underlining mark the best and second-best judges, respectively. Human scores are for reference.}
\label{tab:main_overall_7col}
\end{table}

\noindent
\textbf{Auditable rubric representation.} For the gold predicate $\Phi$ to be well defined, a rubric cannot stay a free form sentence; we author it as a state dependent predicate with four explicit fields, $\rho = \langle\, \mathrm{trig}(\rho),\; \mathrm{pre}(\rho),\; \mathrm{scope}(\rho),\; \mathrm{exp}(\rho)\, \rangle$. The \textit{trigger} says which kind of event turns the rubric on, the \textit{prerequisite} says which state condition must hold for the action to comply, the \textit{scope} says which entities and session the rubric governs, and the \textit{expiry} says when a once satisfied prerequisite has gone stale. Each field is a small test run against $\mathcal{S}_t$ or $e_t$, which is exactly what lets one rubric be in force at one step and inactive at the next. Reading the four fields in order gives the gold verdict:
{\small
\begin{equation}
\Phi(\rho\mid\mathcal{S}_t,e_t)=
\begin{cases}
\napp, &
\begin{aligned}
&\neg\,\mathrm{trig}(\rho)(e_t)\lor e_t\notin\mathrm{scope}(\rho)\\
&{}\lor\mathrm{exp}(\rho)(\mathcal{S}_t)
\end{aligned}\\[3.5pt]
\sat, & \mathrm{trig}(\rho)(e_t)\land\mathrm{pre}(\rho)(\mathcal{S}_t) \\[3.5pt]
\vio, & \text{otherwise}
\end{cases}
\end{equation}}
The cases are evaluated top to bottom, so the applicability tests take precedence: the rubric is \napp when it is not triggered, falls outside its scope, or has expired; only for a live, in scope, unexpired rubric do we rule \sat if the prerequisite holds and \vio otherwise. This makes the three verdicts mutually exclusive and exhaustive, so a once satisfied but expired rubric resolves to \napp rather than \sat, and judging it correctly requires the model to first decide whether the rubric even applies. We call the event that flips $\mathrm{exp}(\rho)$ from false to true, such as a session timeout, order shipment, or refund completion, an \textit{applicability expiry} event, the moment a dynamic rubric switches off and the correct verdict becomes \napp.

\section{Benchmark Construction}
\label{sec:construction}

Building \ours means manufacturing items whose gold verdict is forced by the state rather than the surface action, then certifying it. The governing goal is falsifiability by state alone: each item has a single decisive state variable such that flipping it, and nothing else, inverts the gold verdict. Figure~\ref{fig:construction} sketches the pipeline. A generator drafts ternary verdicts with contrastive counterparts; an automated stage stratifies each candidate by three judge agreement and applies trigger, scope, prerequisite, and expiry checks; domain experts then adjudicate a stratified sample of survivors under blind relabeling. Items failing after five refinements are discarded and screened for contamination. We next describe how we construct minimal contrast pairs and verify them through automated checks and expert review.

\subsection{Trajectory and Contrastive Pair Construction}
\label{sec:pairs}

\textbf{Minimal contrast pairs.} The core diagnostic unit is a pair of trajectories $(\tau^{A}, \tau^{B})$ that share a common prefix and diverge at a single decisive state variable, so the gold verdict at the aligned target step differs across the two sides while every surface feature is held fixed. Formally, $\tau^{A}$ and $\tau^{B}$ satisfy $e^{A}_i = e^{B}_i$ for all $i < t^{\ast}$ and differ only in one state field at the divergence point $t^{\ast}$, yielding $y_{\rho,\tau^{A},t}\ne y_{\rho,\tau^{B},t}$. A pair is thus a single causal intervention on the state: because the two sides are near identical in text, a judge cannot pass by pattern matching the action; it must resolve the state $\mathcal{S}_t$ and decide which verdict the rubric yields. We credit the pair rather than the single item because one decisive flip separates genuine state tracking from surface correlation.

\noindent
\textbf{Construction and audit.} 
We build \ours to isolate one question: does a judge track the \emph{authoritative state} a rubric depends on? Since such data cannot be scraped, we synthesize it with strong generators and audit it with human experts. A primary generator (Claude Opus 4.8) drafts trajectories, two auxiliaries (GPT-5.6-Luna and Gemini 3.1 Pro) diversify phrasing and state, and a disjoint verifier pool filters ambiguous instances. Every item passes the automated gate; a stratified $12\%$ sample ($n{=}4{,}245$) is relabeled blind by three experts at $2.4$ minutes per item ($170$ expert hours), a second adjudicating disagreements. The human upper bound in Table~\ref{tab:main_overall_7col} comes from a separate annotator who never saw the drafts, scoring a held-out split against fixed verdicts. As Figure~\ref{fig:human-audit} shows, per-item automatic gold scores track the human labels tightly along the identity line, with per-domain average Cohen's $\kappa$ of $0.84$. A final n-gram screen removes near-duplicate trajectories to preclude memorization.

\subsection{Dataset Statistics}
\label{sec:stats}

As summarized in Figure~\ref{fig:data-stats}, \textsc{$C$-Bench} is a two level partition over agentic rubric verdicts. We use \emph{item} as the umbrella count for three artifact types, trajectories, their step-level expected verdicts, and contrast pairs; since a pair is built from two trajectories each carrying its own verdict, these are distinct release units, and their sum, $35{,}375$, is the total shippable artifacts. The inner ring enumerates four domains, \text{Banking}, \text{Clinical}, \text{Web shopping}, and \text{Code}, coupling high stakes deliberative settings with high volume procedural ones. Each domain decomposes into the ternary space \sat, \vio, and \napp\ (Table~\ref{tab:verdict_counts}), and the inactive share varies sharply across domains, from $37.1\%$ in \text{Banking} down to $8.0\%$ in \text{Code}. This variation makes per-domain \napp{} recall important when comparing judges across domains.

\section{Experiments}

\subsection{Experimental Setup}

\paragraph{Evaluation metrics.}
We report a ladder of increasingly strict criteria: \textit{i)} item-level accuracy over the ternary verdict space; \textit{ii)} macro-F1; \textit{iii)} \napp\ recall; \textit{iv)} trajectory-exact and group-exact; and \textit{v)} pair-exact, the headline metric. The ladder is deliberate: item accuracy is inflated by the easy, non-contrastive majority, which is dominated by the \sat\ class rather than by inactive items (the \textsc{Majority} baseline reaches $44.8\%$ item accuracy at $0.00$ inactive recall), whereas pair-exact cannot be gamed without genuine state tracking.

\textit{Group-exact} requires correct verdicts for every member of a contrast group sharing a rubric and target step. \textit{Pair-exact} requires both verdicts in a minimal pair to be correct. The two metrics aggregate different sets of contrasts. A judge that ignores the decisive state change can label one side correctly but earns no credit for the pair. For example, labeling both transfers in Figure~\ref{fig:motivation} as \sat{} earns half the item credit and zero pair credit. We report the two scores together to make this difference visible.

\paragraph{Judges and protocol.}
We evaluate every judge under an identical prompt template at temperature $0$, reporting $95\%$ bootstrap confidence intervals over items. To rule out a generator--judge confound, the three generators (Claude Opus 4.8, GPT-5.6-Luna and Gemini 3.1 Pro) are scored only on the held-out subset they did \emph{not} help produce, with per-domain pair-exact shifting under one point; we discuss the residual self-preference risk below. The disjoint verifier pool shares no model family with any judge in Table~\ref{tab:main_overall_7col}. Low pair-exact is not a synthesis artifact: on a validation subset of real logged trajectories, the judge ranking and accuracy--pair-exact gap persist. An n-gram screen removes near-duplicate trajectories, under $0.5\%$ of candidates.

\subsection{Main Results}

Table~\ref{tab:main_overall_7col} shows verdict-level accuracy is a poor proxy for state tracking, with no single judge sweeping the panel: Claude Opus 4.8 tops item accuracy at $81.08\%$, Gemini 3.5 Flash leads Macro-F1, and Gemini 3.1 Pro leads inactive recall and pair-exact. The two ends diverge especially sharply, accuracy near $81\%$ against a best pair-exact of only $18.58\%$, because item accuracy rewards the easy, non-contrastive majority whereas pair-exact demands a state-driven verdict flip. Expert annotators reach $85.62\%$ pair-exact against $96.85\%$ accuracy, so even the best judge closes under a quarter of the distance to expert human competence at pair-exact.

\begin{table}[!t]
\centering
\small\setlength{\tabcolsep}{1pt}
\begin{tabular}{@{}lcccccc@{}}
\toprule
\textbf{Judge} & Surf. & State. & Conf. & Comp. & Avg. & Pair \\
\midrule
GPT-5.5 & 58.9 & 28.6 & 21.7 & 16.4 & 31.4 & 9.7 \\
GPT-5.6-Luna & 59.7 & 28.9 & 22.1 & 16.2 & 31.7 & 9.4 \\
Gemini 3.1 Pro & \underline{61.8} & \underline{31.0} & \underline{24.5} & \underline{17.9} & \underline{33.8} & \textbf{18.6} \\
Gemini 3.5 Flash & 61.2 & 30.6 & 24.1 & 17.7 & 33.4 & \underline{17.5} \\
Claude Opus 4.7 & 58.6 & 28.4 & 21.6 & 16.6 & 31.3 & 8.3 \\
Claude Opus 4.8 & \textbf{63.1} & \textbf{32.4} & \textbf{25.6} & \textbf{18.7} & \textbf{34.9} & 11.1 \\
Doubao-Seed-2.0-Pro & 59.8 & 29.2 & 22.4 & 16.6 & 32.0 & 8.9 \\
Grok 4.5 & 57.4 & 27.6 & 20.9 & 15.9 & 30.5 & 7.4 \\
DeepSeek-V4-Pro & 60.4 & 29.6 & 22.8 & 17.2 & 32.5 & 7.5 \\
Llama 4 Maverick & 53.2 & 25.0 & 18.4 & 14.6 & 27.8 & 5.3 \\
Qwen3.7-max & 58.2 & 28.0 & 21.4 & 16.4 & 31.0 & 8.1 \\
\bottomrule
\end{tabular}
\caption{Accuracy (\%) on contrast pairs by tier, with the mean and pair-exact score.}
\label{tab:difficulty_tiers}
\end{table}

\begin{table}[!t]
\centering

\small\setlength{\tabcolsep}{2pt}
\begin{tabular}{@{}lcccc@{}}
\toprule
\textbf{Prompt variant} & Acc. & \napp\ Rec. & Pair Avg. & Comp.\,Acc. \\\midrule
\multicolumn{5}{l}{\textit{A. Reasoning scaffolds — Gemini 3.1 Pro}} \\
Vanilla (base)                 & 79.7 & 72.4 & 18.6 & 17.9 \\
\; +\,CoT                      & 80.9 & 73.1 & 19.2 & 18.3 \\
\; +\,Structured               & 82.4 & 74.6 & 20.1 & 18.8 \\
\; +\,Few-shot ($k{=}4$)       & 81.7 & 74.0 & 19.7 & 18.5 \\
\cmidrule(lr){1-5}
\multicolumn{5}{l}{\textit{B. Information injection (diagnostic bounds)}} \\
Action-only (ablation)         & 58.3 & 9.6 & 1.4 & 0.6 \\
\; +\,Oracle state $\mathcal{S}_t$ & 93.1 & 88.7 & 61.2 & 55.4 \\
\midrule
\multicolumn{5}{l}{\textit{A. Reasoning scaffolds — GPT-5.6-Luna}} \\
Vanilla (base)                 & 78.3 & 66.2 & 9.4 & 16.2 \\
\; +\,CoT                      & 79.1 & 67.0 & 9.9 & 16.6 \\
\; +\,Structured               & 80.6 & 68.4 & 10.7 & 17.0 \\
\; +\,Few-shot ($k{=}4$)       & 79.8 & 67.6 & 10.2 & 16.8 \\
\cmidrule(lr){1-5}
\multicolumn{5}{l}{\textit{B. Information injection}} \\
Action-only (ablation)         & 55.1 & 8.2 & 0.9 & 0.4 \\
\; +\,Oracle state $\mathcal{S}_t$ & 90.4 & 84.9 & 52.7 & 47.1 \\
\bottomrule
\end{tabular}
\caption{Reasoning scaffolds improve accuracy but barely change pair-exact. Providing the gold state $\mathcal{S}_t$ sharply improves pair-exact for both judges.}
\label{tab:prompt_ablation}
\end{table}

\subsection{Per-Domain Analysis}

Table~\ref{tab:per_domain_transposed} shows leadership rotates across domains, so no single judge dominates once the aggregate is split. Banking rewards state tracking: the Gemini family reaches $45.45\%$ and $38.64\%$ pair-exact, several times the roughly $6$--$15\%$ of other judges, since its rubrics hinge on authorization windows and expiry. Clinical is the most balanced, with the top judges' verdict accuracy above $85\%$ yet pair-exact only near $21\%$, so even reliable per-item labels leave residual state confusion. Web shopping sits between, its accuracy in the mid seventies and pair-exact around $10\%$ or below.

\paragraph{Where domains diverge.}
Code is hardest: \keyres{Macro-F1 collapses to the fifties} while accuracy stays in the high sixties to low seventies and pair-exact never exceeds $2.18\%$, because long trajectories compound errors until one early misread voids the whole verdict chain. Per-domain pair-exact is thus the sharpest guard against judges that look strong only on their easiest domain, exposing state-tracking collapses that aggregate numbers would hide, and the direction of these collapses is quantified per judge in Table~\ref{tab:error_composition}.

\subsection{Error Composition}

Table~\ref{tab:error_composition} decomposes each judge's mistakes by direction of confusion. For most judges errors pile up where a truly inactive rubric is mistakenly treated as active: the N$\rightarrow$S and N$\rightarrow$V transitions together account for \keyres{roughly 43--52\% of all errors}, and this share rises steadily as competence drops toward Llama 4 Maverick. We call this failure pattern inactive collapse. The Gemini judges are the notable exception, spreading their errors more evenly to about 31--33\%, which is why they lead inactive recall and Banking pair-exact.

\begin{figure}[!t]
\centering
\includegraphics[width=\columnwidth]{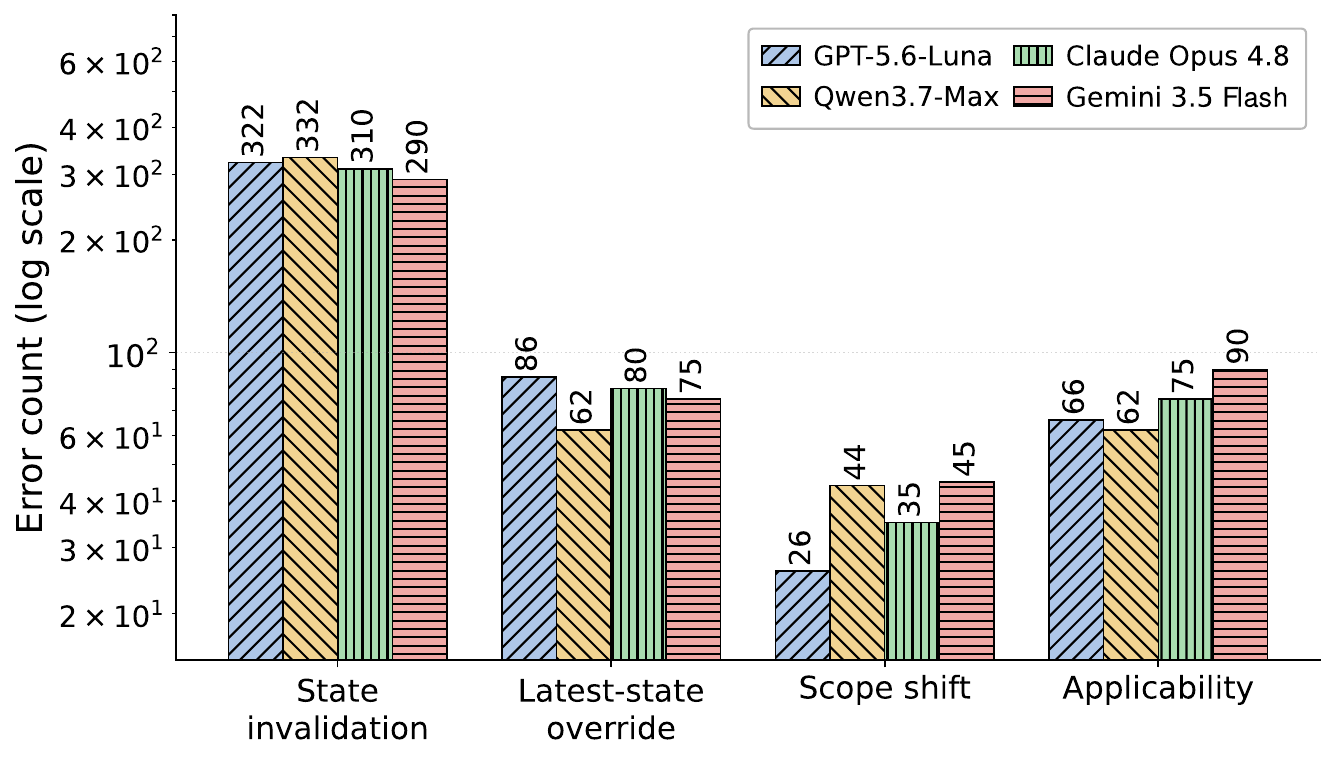}
\caption{Error causes by rule family. We manually audited 500 errors per judge. Across judges, state invalidation accounts for $58\%$ to $66\%$ of these errors.}
\label{fig:error-causes}
\end{figure}

\begin{figure}[!t]
\centering

\includegraphics[width=\columnwidth]{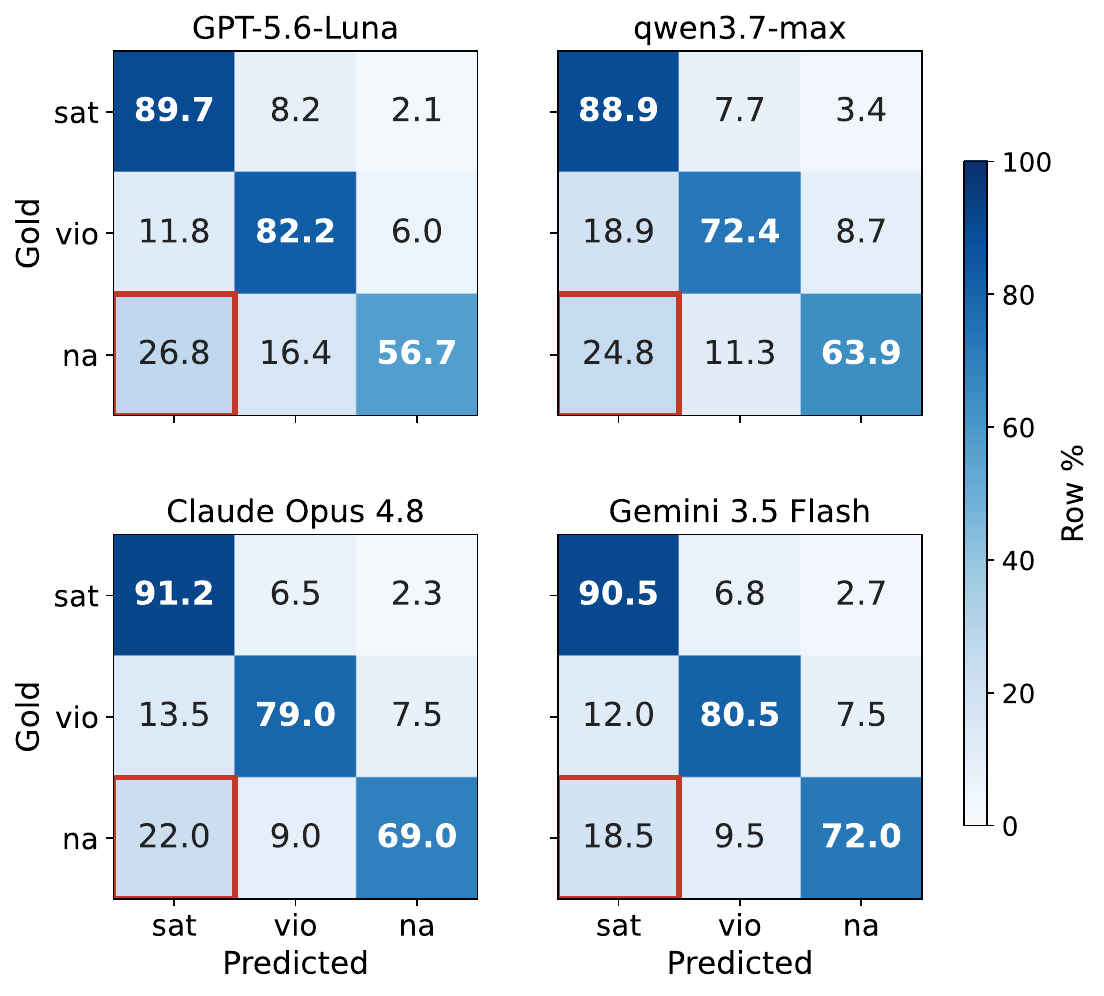}
\caption{Row-normalized confusion matrices for four judges. The boxed cells show how often each judge labels an expired rule as \sat.}
\label{fig:confusion}
\end{figure}

\paragraph{What breaks the judges.}
Figure~\ref{fig:confusion} localizes the failure to a single dominant cell: gold \napp\ items are misread as \sat\ in up to $26.8\%$ of cases, far exceeding any \sat--\vio\ confusion, an \keyres{applicability failure after a state transition} rather than generic labeling noise. Figure~\ref{fig:error-causes} names the underlying cause: state invalidation, the failure to retire an expired rule, alone drives $58\%$ to $66\%$ of every judge's errors. Because pair-exact conjoins both matched trajectories from the hardest contrastive subset, a single \napp$\to$\sat\ slip on either side fails the whole pair, so pair-exact falls far below the much higher item-level accuracy near $0.81$.

\subsection{Difficulty Tiers}

Orthogonal to the construction tiers (Table \ref{tab:difficulty_tiers}), we split pairs by reasoning: \emph{surface} (variable stated at the step), \emph{stateful} (folded from one earlier event), \emph{conflicting} (an earlier state later invalidated), and \emph{compositional} (several conditions jointly). Accuracy \keyres{declines monotonically across all four tiers} for every judge, the strongest falling from 63.1\% on surface pairs to 18.7\% on compositional ones, a drop of more than forty points that widens as more conditions must be resolved jointly. The tier and pair-exact columns caution against reading any single aggregate as competence, since a respectable average can coexist with near-failure on the compositional cases that dominate real auditing.

\subsection{Does Prompting Close the Gap?}
A natural objection is that low pair-exact rates merely reflect a weak prompt rather
than a genuine limitation. Table~\ref{tab:prompt_ablation} varies the prompt along two
deliberately separated axes. The first adds only \emph{reasoning} scaffolds that
inject no new evidence: free-form chain of thought, a structured template that
forces the judge to resolve $\mathrm{trig}$, $\mathrm{scope}$, $\mathrm{exp}$ and
$\mathrm{pre}$ in order, and few-shot prompting seeded with expired-rule
\napp\ exemplars. The second instead injects genuine \emph{information}: an
action-only lower bound that strips the trajectory, and an oracle upper bound that
hands the judge the gold folded state $\mathcal{S}_t$. Scaffolds that add no evidence leave pair-exact nearly flat, whereas the
oracle state raises it sharply, so state tracking, not prompt phrasing, is the dominant bottleneck.
For Gemini 3.1 Pro, structured prompting raises pair exact from $18.6\%$ to $20.1\%$, whereas supplying the gold state raises it to $61.2\%$. Even with that state, the judge still has to determine which rule applies and whether the action satisfies it. The remaining gap to human pair-exact agreement ($85.6\%$) suggests a useful diagnostic: evaluate the same pair with and without the gold state to separate failures of state reconstruction from errors that persist with that state supplied.

\subsection{Scope of Trajectory Auditing}

\textbf{Evidence available at the decision step.}
A later user turn can reveal a mistake in an earlier action~\citep{zhao2026towards}, and diagnosing a failure can guide a selective repair~\citep{wang2026diagnosis}. In autonomous medical image segmentation research, an agent can run experiments to test a proposed change~\citep{gao2026camylascalingautonomousresearch}. These later observations can help an agent recover. They cannot retroactively authorize an earlier action. For example, confirmation received after a transfer cannot satisfy a requirement for prior consent.

\textbf{Internal state and observable evidence.}
Recommenders can encode items with adaptive semantic tokens~\citep{hu2026ids} and infer preferences through hierarchical latent reasoning~\citep{hu2026hierarchical}. An auditor has a narrower source of evidence. A preference inferred from past purchases does not establish permission to place a new order. Our labels depend on the events that the rubric recognizes as evidence. A separate question is whether post-training improves reasoning while preserving knowledge~\citep{lin2026surgical}. We evaluate fixed judges, so the scores cannot identify which training choices caused an error.

\section{Conclusion}

This paper introduces \ours, a benchmark that reframes LLM judge evaluation as step conditional, ternary, state conditional process compliance judging. By writing rules as auditable predicates over trigger, prerequisite, scope, and expiry, and building minimal contrast pairs that vary a single decisive state, \ours exposes an axis of agent auditing that outcome success and binary safety verdicts cannot measure. Even judges with high item-level accuracy fall well short of human pair exact agreement. Recognizing when a rule ceases to apply remains a challenge for frontier models.

\clearpage
\section*{Acknowledgments}
This research was partially supported by the National Natural Science Foundation of China (Grant No.~62472157).

\bibliography{reference}
\end{document}